\documentclass[11pt]{article}
\usepackage[final]{acl} 
\usepackage{hyperref}
\usepackage{url}
\usepackage{amsthm}
\usepackage{amsmath}
\usepackage{amssymb}
\usepackage{booktabs}
\usepackage{fontawesome5}
\usepackage{graphicx}
\usepackage{xcolor}
\usepackage{etoc}
\usepackage{multirow}
\usepackage{natbib}
\usepackage{tcolorbox}
\tcbuselibrary{skins}
\usepackage{enumitem}
\usepackage{times}
\usepackage{latexsym}
\usepackage[T1]{fontenc}
\usepackage[utf8]{inputenc}
\usepackage{microtype}
\usepackage{inconsolata}
\usepackage{float}

\newcommand{\hficon}{%
  \raisebox{-0.2\height}{%
    \includegraphics[height=1.1em]{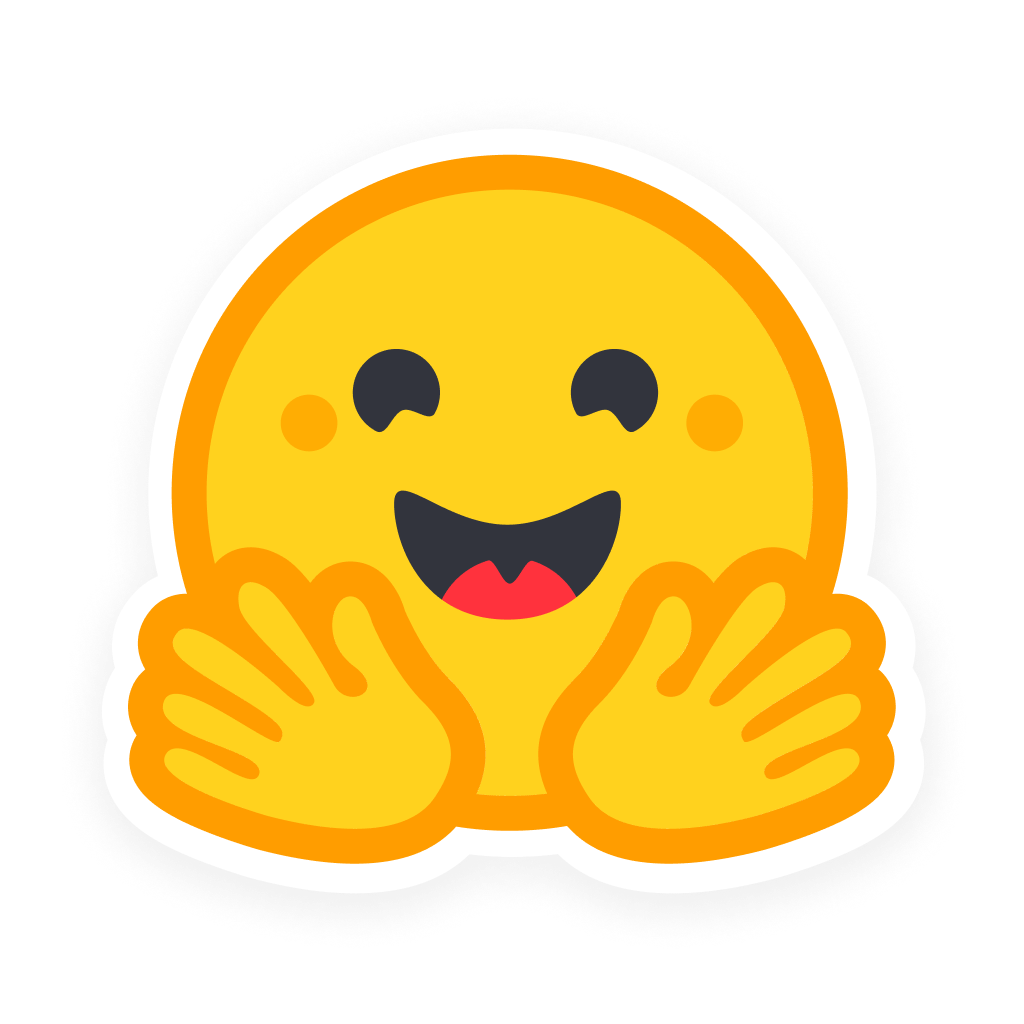}%
  }%
}
\newcommand{\Set}{\mathcal{S}}
\newcommand{\M}{\mathcal{M}}
\newcommand{\J}{\mathcal{J}}
\newcommand{\ptheta}{p_{\theta}}
\newcommand{\pt}{\ptheta}
\newcommand{\Mh}{\hat{\M}}
\newcommand{\Jh}{\hat{\J}}
\newcommand{\Gh}{\hat{\mathcal{G}}}
\newcommand{\G}{\mathcal{G}}
\newcommand{\worst}[1]{#1$^{\dagger}$}
\newcommand{\KL}[2]{\mathrm{KL}\left[#1\,\|\,#2\right]}

\theoremstyle{plain}

\newtheorem{lemma}{Lemma}
\theoremstyle{definition}
\newtheorem{definition}{Definition}
\theoremstyle{remark}

\title{From Coupling to Adaptation: Proxy-Guided Test-Time Decoding for Masked Diffusion Language Models}

\author{
  \textbf{Devichand Budagam\textsuperscript{1}},
  \textbf{Chaitanya Manem\textsuperscript{2}},
  \textbf{Pratik Prabhanjan Brahma\textsuperscript{2}},
\\
  \textbf{Emad Barsoum\textsuperscript{2}},
  \textbf{Bishal Santra\textsuperscript{3}},
  \textbf{Manish Gupta\textsuperscript{4}},
  \textbf{Pawan Goyal\textsuperscript{1}}
\\
\\
  \textsuperscript{1}Indian Institute of Technology Kharagpur, India \quad
  \textsuperscript{2}AMD, India \quad
  \textsuperscript{3} Microsoft Research, India \quad
  \textsuperscript{4}Microsoft, India 
\\[0.6em]
  \small
  \textbf{Correspondence:}
  \href{mailto:devichand579@kgpian.iitkgp.ac.in}
       {devichand579@kgpian.iitkgp.ac.in}
\\[0.5em]
  \small
  \href{https://huggingface.co/collections/devichand/schedulerlens}
       {\hficon\  https://huggingface.co/collections/devichand/proxy-dlms}
  \hspace{1.5em}
  \href{https://github.com/devichand579/proxy_dlms}
       {\faGithub\ https://github.com/devichand579/proxy\_dlms
    }
}
\begin{document}
\maketitle
\begin{abstract}
Masked Diffusion Language Models (MDLMs) generate text by unmasking several tokens per step, so their output quality depends on the unmasking scheduler, which decides which positions to reveal at each step. Schedulers are usually evaluated in isolation, hiding how they interact with models, tasks, and step budgets. Across 6 schedulers, 3 MDLMs, 4 tasks, and 3 budgets, we find that scheduler rankings are unstable: a scheduler that is best in one configuration can be near-worst in another. To explain this, we decompose generation error into a prediction error, from how the model fills the revealed positions, and a selection error, from which positions are revealed together, and introduce observable proxies for each. On a synthetic grammar with exact errors, the proxies recover the true scheduler ranking, and on real tasks they track evaluation scores. History-matched interventions show that model--scheduler interactions act mainly through position selection: when the scheduler lets the model choose positions, models differ more in what they select than in how they predict, and score differences follow how much their selections overlap. Finally, since the proxies are observable early in decoding, they can guide decoding at test time: choosing a scheduler per input after a few steps recovers 69--85\% of the best scheduler's gain over a random choice while saving 58--64\% of the compute of running every scheduler, and choosing among sampled trajectories exceeds deterministic decoding by up to 6.8 points where sampling is cheap.
\end{abstract}
\section{Introduction}
\label{sec: intro}
Masked Diffusion Language Models (MDLMs) extend diffusion models from continuous data to discrete textual token sequences~\citep{NEURIPS2021_958c5305,NEURIPS2024_eb0b13cc,nie2026large}. Instead of traditional autoregressive left-to-right decoding, MDLMs begin with a fully masked sequence and iteratively denoise it, unmasking multiple tokens at arbitrary, non-contiguous positions across the sequence in parallel at each step. Generation needs (1) \textbf{prediction: }a model that predicts a distribution for each masked position and (2) \textbf{selection: }a scheduler that chooses how many tokens to unmask and which ones. The challenge is that tokens revealed in the same step are typically sampled independently from their predicted distributions, even though the underlying text may contain strong dependencies among them. As a result, unmasking mutually dependent tokens simultaneously can degrade sample quality, even with a strong model. Avoiding this would mean knowing where the dependencies lie, which is a property of the true data distribution the scheduler cannot directly access, so it depends on inference time methods. Some schedulers use model-dependent uncertainty at inference time (e.g., confidence, margin and entropy)~\cite{kim2025trainworstplanbest, ben-hamu2026accelerated}; others enforce a fixed prior through human-defined rules or policy functions~\cite{luxembourg2026planspeeddilatedscheduling}. These are alternative estimators of the same latent quantity, whether a set of tokens is safe to unmask together given what is already fixed. This leads us to the question: 
\begin{quote}
\textbf{\emph{How does the performance of a scheduler vary across models and tasks? What are the main reasons for these differences, and can we detect and mitigate them early in the test-time unmasking process to improve performance or computational efficiency?}} 
\end{quote}
To answer this question, we should evaluate the \emph{coupling} between models and schedulers, how the two components jointly shape prediction and selection rather than ranking either component in isolation on downstream benchmarks. Scheduler focused work typically compares decoding methods while treating models independently~\citep{arriola2025block,ben-hamu2026accelerated,luxembourg2026planspeeddilatedscheduling,mo2025decodinglargelanguagediffusion}, while model-focused work compares checkpoints or training methods while treating schedulers independently~\citep{nie2026large,ye2025dream7bdiffusionlarge,zhu2025llada15variancereducedpreference}. Each approach is defensible on its own, but neither can reveal the effects that only emerge when both the models and the schedulers are varied together. We particularly focus on the research questions shown in Figure~\ref{fig:rqs}.
\begin{figure}[t]
\begin{tcolorbox}[
  colback=blue!5!white, colframe=blue!50!black, coltext=black,
  coltitle=white, colbacktitle=blue!50!black,
  title=\textbf{Research Questions}, fonttitle=\normalsize,
  boxrule=0.8pt, arc=2pt,
  left=8pt, right=8pt, top=6pt, bottom=6pt,
  toptitle=2pt, bottomtitle=2pt,
  before skip=8pt, after skip=8pt
]
\setlength{\parindent}{0pt}\setlength{\parskip}{4pt}
\hangindent=2.6em\hangafter=1
\makebox[2.6em][l]{\textbf{RQ1:}}How does the performance of a scheduler change with the model, task, and step budget?\par
\hangindent=2.6em\hangafter=1
\makebox[2.6em][l]{\textbf{RQ2:}}What are the main factors for the change in performance of  a scheduler across models, tasks and step budgets?\par
\hangindent=2.6em\hangafter=1
\makebox[2.6em][l]{\textbf{RQ3:}}
How can we identify and mitigate the factors affecting the performance early during the unmasking and improve performance or compute efficiency?
\par
\end{tcolorbox}
\caption{The three research questions that guide our study}
\label{fig:rqs}
\end{figure}
Our contributions are as follows:
\begin{itemize}
\setlength{\itemsep}{1pt}\setlength{\parskip}{0pt}\setlength{\topsep}{2pt}
  \item \textbf{Performance of schedulers and models across configurations (RQ1): } 
Across $6$ schedulers, $3$ MDLMs, $4$ tasks, and $3$ step budgets, we show that scheduler rankings are unstable: the same scheduler can rank first in one configuration\footnote{Throughout the paper, a \emph{configuration} is a (model, scheduler, task,
step budget) quadruple. When an analysis or result holds some of these factors fixed, we state which ones, and results are aggregated over the
remaining factors.} and near last in another.

  \item \textbf{Mechanistic explanation of model--scheduler interactions (RQ2):} We derive observable proxies for prediction and selection errors and validate them against exact oracle errors on a synthetic grammar. History-matched interventions show that models differ mainly in which positions they select: under schedulers that let the model choose positions, the change in selection error exceeds the change in prediction error in 31 of 36 configurations (median $6.2\times$, relative to each proxy's scale), and the score change between models tracks how much their selections overlap ($\rho=0.63$).

\item \textbf{Early scheduler selection (RQ3):} Running several schedulers for $t_0{=}8$ steps and completing only the one with the lowest proxy improves over a randomly chosen scheduler in 27--31 of 36 configurations and recovers 69--85\% of the best scheduler's gain over random, without fixing a scheduler in advance.

  \item \textbf{Proxy-guided test-time scaling (RQ3):} We show that by ranking stochastically sampled trajectories by the generation error proxy after $t_0{=}32$ steps and completing only the best one exceeds deterministic decoding by $0.6$ to $6.8$ points in $8$ of $24$ configurations and improves over random sampling in $20$ of $24$.
  
  \item \textbf{Decoding trajectories: }We release the step-level decoding trajectories of all configurations to support future analysis of MDLM decoding (Appendix~\ref{app:traces}).
\end{itemize}
\section{Related Work}
\label{sec:realted}
A scheduler chooses which masked token positions to reveal (\emph{ordering}) and how many to reveal at once (\emph{parallelism}). Some works propose schedulers and evaluate their performance and generation speed, while analytical studies characterise and understand scheduler properties like ordering and parallelism and their effects on performance.
\paragraph{Unmasking schedulers:}
Early masked DLMs \citep{NEURIPS2024_eb0b13cc,nie2026large} unmasked the
highest-confidence tokens greedily. Block Diffusion \citep{arriola2025block} imposes
semi-autoregressive locality; the EB-Sampler \citep{ben-hamu2026accelerated} bounds
cumulative entropy to set how many tokens to unmask; dilated scheduling
\citep{luxembourg2026planspeeddilatedscheduling} fixes token positions geometrically before
generation; and FDM \citep{mo2025decodinglargelanguagediffusion} spends a lookahead
pass per step. Theoretical treatments of ordering include
\citep{kim2025trainworstplanbest} and \citep{zheng2025masked}, with uncertainty-driven
and search-based decoding studied by
\citep{chen2025optimizingdecodingpathsmasked,cao2026searchaccelerateconfidenceswitchedposition}
and \citet{luo2026selfrewardingsequentialmontecarlo}. A parallel line of work learns the policy
rather than fixing it
\citep{liu2025think,huang2025dontsettleearlyselfreflective,jazbec2026learningunmaskingpoliciesdiffusion,chen2026dultraultrafastdiffusionlanguage,qian2026d3llmultrafastdiffusionllm}.

\paragraph{Understanding parallel generation of tokens:}
\citet{zhong2026parallelismgenerationordermasked} characterise the
parallelism--quality trade-off; \citet{jiang2025diffusionlanguagemodelsprovably} show
MDLMs are provably optimal parallel samplers under conditional independence; and
\citet{bansal2026enablingapproximatejointsampling} relax that assumption to enable
approximate joint sampling. \citet{zhang2026generationorderparalleldecoding} separate order
sensitivity from parallelization bias, showing that the benefit of easy-first decoding
grows with model error and that factorised parallel decoding can incur unbounded reverse
KL error. \citet{wainwright2026datageometrymaskingdiffusion} tie KL discretization error to a data-geometric
complexity measure and derive certified-optimal unmasking schedules, while
\citet{ni2026flexibilitytraparbitraryorder} find that arbitrary-order decoding lets MDLMs bypass high-uncertainty tokens, collapsing solution coverage on reasoning tasks. 
\section{Preliminaries on MDLMs}
\label{sec:preliminaries}
Consider generating a sequence of length $L$ over $T$ decoding steps. At step $t \in \{1,\ldots,T\}$, let $X_t$ denote the partially revealed sequence and $z_t$ denote the set of token positions that remain masked, with $z_1 = [L]$ and $z_{T+1} = \emptyset$, where $[L]$ denotes the initial set of all tokens in the sequence to be generated which are masked.
For each masked position $i \in z_t$, the model predicts a marginal distribution $p_\theta(x_i \mid X_t)$. A scheduler $\phi$ then selects a subset of token positions $\Set_t = z_t \setminus z_{t+1}$ 
to \emph{unmask}; tokens at these token positions are sampled independently from their predicted marginals, producing the next state $X_{t+1}$. We write $q$ for the data distribution and $p_{\theta,\phi}$ for the distribution induced by model $p_\theta$ together with scheduler $\phi$. $\KL{\cdot}{\cdot}$ denotes the KL divergence.


In our experiments we study three representative MDLMs: LLaDA-8B-Base (LLaDA)~\citep{nie2026large}, LLaDA-1.5~\citep{zhu2025llada15variancereducedpreference}, and Dream-7B (Dream)~\citep{ye2025dream7bdiffusionlarge}. These models differ substantially in how they are initialised and trained, providing a useful testbed for understanding why the same scheduling strategy can behave differently across MDLMs. See Appendix~\ref{app:model-training} for further details on differences in training strategies for the above MDLMs.

\begin{definition}[Scheduler]
\label{def:scheduler}
A scheduler $\phi$ maps the current decoding state $X_t$ to a set of token positions $\Set_t\subseteq z_t$ to unmask. 

A scheduler is \emph{deterministic} if, for a given decoding state $X_t$, it always returns the same selection set $\mathcal{S}_t=\phi(X_t,p_\theta(\cdot|X_t))$. Otherwise, it is \emph{stochastic} and defines a distribution over possible selection sets.
\end{definition}

\paragraph{Generation Error Decomposition:} For a scheduler that independently samples unmasked (committed\footnote{We use \emph{unmask}, \emph{reveal}, and \emph{commit} interchangeably to mean selecting a masked token position and fixing its token value; we use \emph{unmask} for the action and \emph{committed} for the resulting tokens.}) tokens from $p_\theta$, generation error admits the decomposition \citep{ben-hamu2026accelerated} 
\begin{equation}
\KL{q}{p_{\theta,\phi}} \le \mathbb{E}_{q_\phi}\bigl[\textstyle\sum_{t=1}^{T} \M_t(\Set_t;\theta) + \J_t(\Set_t)\bigr]
\label{eq:generation_error}
\end{equation}
Writing $q_t(\cdot) = q(\cdot \mid X_t)$ and $p_{\theta,t}(\cdot) = p_\theta(\cdot \mid X_t)$, the prediction error is
\begin{equation}
\M_t(\Set_t;\theta) = \textstyle\sum_{i\in \Set_t} \KL{q_t(x_i)}{p_{\theta,t}(x_i)}
\label{eq:M}
\end{equation}
which measures inaccuracies in model marginals. The selection error is
\begin{equation}
\J_t(\Set_t) = \KL{q_t(x_{\Set_t})}{\textstyle\prod_{i\in \Set_t} q_t(x_i)}
\label{eq:J}
\end{equation}
which measures conditional dependence ignored when multiple positions are revealed independently at the same step. At each step $t$, we define the generation error as $\G_t = \M_t + \J_t$. For a deterministic scheduler, the bound holds with equality. Moreover, for a fixed history $X_t$ and selection set of tokens $\Set_t$, $\J_t(\Set_t)$ depends only on the data distribution and not on model probabilities. See Appendix~\ref{app:generation error} for proof. 
\section{RQ1: Performance of Schedulers and Models Across Configurations}
\label{sec:rq1}
\begin{table*}[h]
\centering\small\setlength{\tabcolsep}{4pt}
\begin{tabular}{llcccccccccccc}
\toprule
& & \multicolumn{4}{c}{LLaDA-8B-Base} & \multicolumn{4}{c}{LLaDA-1.5} & \multicolumn{4}{c}{Dream-7B} \\
\cmidrule(lr){3-6}\cmidrule(lr){7-10}\cmidrule(lr){11-14}
$T$ & Scheduler & HE & MBPP & GSM8K & M500 & HE & MBPP & GSM8K & M500 & HE & MBPP & GSM8K & M500 \\
\midrule
\multirow{6}{*}{128} & PD & 13.4 & 16.6 & \worst{50.3} & 16.0 & 18.9 & 25.8 & 40.5 & 22.0 & \worst{3.0} & 28.8 & \worst{43.7} & 17.4 \\
 & BD & 13.4 & \worst{14.6} & 52.2 & \worst{15.0} & \worst{15.2} & \worst{21.4} & \underline{58.1} & 22.2 & 4.3 & \worst{26.0} & 44.6 & \worst{14.2} \\
 & DUS & \worst{12.8} & \underline{29.2} & 61.3 & 18.2 & 20.7 & \underline{33.0} & \textbf{70.3} & \textbf{25.4} & \worst{3.0} & 37.6 & 50.9 & 18.2 \\
 & Top-$k$-C & \underline{24.4} & 26.8 & \underline{65.2} & \underline{26.4} & \underline{32.3} & 31.2 & 44.0 & \worst{19.4} & \underline{7.9} & \underline{43.6} & \underline{66.9} & \underline{29.2} \\
 & Top-$k$-M & 17.7 & 19.6 & 64.4 & 23.2 & 31.1 & 31.2 & \worst{38.4} & 21.2 & \underline{7.9} & 37.2 & 59.1 & 28.4 \\
 & EB & \textbf{31.7} & \textbf{33.0} & \textbf{69.0} & \textbf{29.4} & \textbf{37.2} & \textbf{36.6} & 51.7 & \underline{23.4} & \textbf{14.0} & \textbf{52.6} & \textbf{72.3} & \textbf{38.2} \\
\midrule
\multirow{5}{*}{256} & PD & 26.2 & 29.8 & 65.5 & \underline{25.6} & 33.5 & 33.6 & 50.0 & \worst{22.4} & 9.1 & \underline{44.4} & 67.7 & \worst{30.8} \\
 & BD & \worst{23.8} & \worst{28.6} & 65.1 & 25.0 & \worst{26.8} & \worst{32.8} & \textbf{71.8} & \textbf{32.0} & \underline{10.4} & \worst{41.0} & \underline{68.2} & 31.6 \\
 & Top-$k$-C & 25.0 & 29.8 & \underline{65.6} & \underline{25.6} & 30.5 & 33.6 & 50.0 & \worst{22.4} & \worst{7.9} & \underline{44.4} & 67.7 & \worst{30.8} \\
 & Top-$k$-M & \underline{26.8} & \underline{30.2} & \worst{64.7} & \worst{24.8} & \underline{35.4} & \underline{35.8} & \worst{46.1} & 23.6 & 9.1 & 42.4 & \worst{60.0} & \underline{33.4} \\
 & EB & \textbf{32.9} & \textbf{40.2} & \textbf{69.6} & \textbf{32.6} & \textbf{39.0} & \textbf{39.4} & \underline{55.0} & \underline{24.6} & \textbf{13.4} & \textbf{55.8} & \textbf{72.6} & \textbf{39.2} \\
\midrule
\multirow{3}{*}{512} & PD & \textbf{34.1} & \worst{39.6} & \worst{69.6} & \textbf{33.2} & \textbf{39.6} & \underline{39.4} & \underline{55.8} & \worst{24.2} & \worst{12.2} & \textbf{55.4} & \underline{73.0} & \textbf{40.6} \\
 & BD & \worst{32.9} & \textbf{40.2} & \textbf{69.7} & \worst{31.4} & \underline{39.0} & \textbf{40.0} & \textbf{77.5} & \textbf{36.0} & \textbf{16.5} & \underline{55.2} & \textbf{76.0} & \underline{40.4} \\
 & EB & \textbf{34.1} & \worst{39.6} & \worst{69.6} & \underline{32.6} & \worst{35.4} & \worst{38.6} & \worst{55.1} & \underline{25.8} & \underline{14.0} & \worst{54.6} & \worst{72.6} & \worst{39.0} \\
\bottomrule
\end{tabular}
\caption{Evaluation score (\%) across 168 distinct configurations, grouped by step budget $T$. Within each budget, the best scheduler per model and task is in \textbf{bold}, the second best is \underline{underlined}, and the last-ranked is marked with $^{\dagger}$. Because the generation sequence length is fixed at $L=512$ tokens and DUS, Top-$k$-C, and Top-$k$-M use their default settings, a few configurations at $T\in\{256,512\}$ are not supported. See Appendix~\ref{app:nfe} for additional results.} 
\label{tab:performance}
\end{table*}
\paragraph{Schedulers and benchmarks:} We study six schedulers that differ in \emph{which} token positions they unmask and \emph{how many} per step. Pure Diffusion (PD)~\citep{nie2026large} and Block Diffusion (BD)~\citep{arriola2025block} reveal the most confident token positions globally or within left-to-right blocks, at a rate fixed by the step budget; Top-$k$-C and Top-$k$-M~\citep{kim2025trainworstplanbest} reveal $k$ token positions per step ranked by confidence or margin between highest confident tokens; the EB-Sampler (EB)~\citep{ben-hamu2026accelerated} reveals tokens until an entropy budget is exhausted; and Dilated scheduling (DUS)~\citep{luxembourg2026planspeeddilatedscheduling} fixes token positions before generation, independent of the model. We evaluate on HumanEval (HE)~\citep{chen2021evaluating}, MBPP~\citep{austin2021program}, GSM8K~\citep{cobbe2021gsm8k}, and MATH-500 (M500)~\citep{lightman2023lets},
reporting \emph{pass@k} for code generation tasks with $k=1$ unless mentioned otherwise and \emph{exact-match} for mathematical reasoning tasks, which we jointly call as \emph{evaluation score}. We further define the \emph{number of function evaluations} (NFE), i.e., the number of model forward passes per input sequence, and also define the \emph{commit fraction} ($f$), the proportion of the generation window that remains unmasked when decoding terminates or until a prefix step $t_0$. All results presented are averaged over the input sequences. For each configuration, we consider default hyperparameters for all schedulers from their original reported best performances except the generation length of $L=512$ tokens and $T\in\{128,256,512\}$. Please see Appendix~\ref{app:exp_setup} for experimental setup and other results.

Table~\ref{tab:performance} shows that no scheduler is uniformly the best, and that the ranking changes along each axis of the configuration. \emph{Model:} at $T{=}128$, EB is best on $10$ of $12$ configurations, yet with LLaDA-1.5 it falls to third on GSM8K ($51.7$ vs.\ $69.0$ with LLaDA and $72.3$ with Dream), while DUS, which ranks only fourth on GSM8K for both LLaDA ($61.3$) and Dream ($50.9$), becomes the best scheduler ($70.3$). Since LLaDA-1.5 differs from LLaDA only by preference fine-tuning, this reversal arises from a change in the model's predictions rather than its architecture. \emph{Task:} For LLaDA-1.5 at $T{=}256$, BD is best on both mathematical reasoning benchmarks ($71.8$ on GSM8K, $32.0$ on MATH500) but last on both coding benchmarks. \emph{Budget:} EB's accuracy saturates as the budget grows (e.g., $51.7\rightarrow55.1$ with LLaDA-1.5 on GSM8K from $T{=}128$ to $512$), whereas PD and BD improve steadily (BD: $58.1\rightarrow77.5$), so that at $T{=}512$ PD or BD is best on $11$ of $12$ configurations. These reversals are large: at $T{=}128$, the gap between the best and worst scheduler reaches $31.9$ points with LLaDA-1.5 on GSM8K, and every scheduler except EB ranks last on at least one configuration. A single global scheduler choice therefore leaves substantial evaluation score unrealised, motivating an explanation of this behaviour (RQ2)).
\section{RQ2: How Does Prediction and Selection Mechanisms Affect the Performance of Schedulers}
\label{sec:rq2}
RQ1 shows that scheduler rankings shift with model, task, and budget, but evaluation score alone cannot explain the behaviour. The generation error (Eq.~\ref{eq:generation_error}) splits each step's error into two sub-errors that match the prediction ($\M_t$) and selection mechanisms ($\J_t$) of MDLM generation. $\M_t$ depends on the model's marginal predictions at the unmasked token positions, so it measures \emph{prediction}. $\J_t$ depends only on which token positions are unmasked together, so it measures \emph{selection}. A model-scheduler coupling must therefore surface in one or both terms: a model's internal scores (\emph{confidence or entropy}) may lead the scheduler to commit tokens the model predicts poorly (raising $\M_t$), or to group tokens that depend on each other (raising $\J_t$). Since the true errors are intractable on natural text, we define observable proxies for both terms whose sum is defined as \emph{generation proxy} (\S\ref{sec:proxies}) and validate them against true errors on synthetic data where true errors are computable (\S\ref{sec:proxy-validation}). We further use them to attribute performance differences between configurations to prediction or selection errors (\S\ref{sec:channels}).

\subsection{Observable Proxies}
\label{sec:proxies}
At step $t$, we compute both proxies from the model's pre-commit quantities on the committed set $\Set_t$. For each $i \in \Set_t$, let $\hat x_i = \arg\max_v p_\theta(v\mid X_t)$, $c_i = p_\theta(\hat x_i\mid X_t)$, and $g_i = H_{p_\theta}(x_i\mid X_t)$.

\paragraph{Prediction proxy:} If the data conditional is a point mass on $\hat x_i$, the marginal KL equals $-\log c_i \le g_i$. We therefore measure prediction error over low-entropy commitments:
\begin{equation}
\Mh_t = \textstyle\sum_{i\in\Set_t} -\log c_i\,\mathbf{1}[g_i \le \tau_t]
\label{eq:mhat}
\end{equation}
where $\tau_t = \mathrm{median}\{g_i : i \in \Set_t\}$ is the median entropy of the tokens committed at step $t$. Entropy scales shift across decoding steps, so a fixed threshold can discard every committed token at high-entropy steps. The gated set $A_t = \{i \in \Set_t : g_i \le \tau_t\}$ satisfies $|A_t| \ge \lceil |\Set_t|/2 \rceil$. If the data assigns mass at least $1-\delta_i$ to $\hat x_i$ and $p_\theta$ assigns at least $\eta_i > 0$ to every data-supported token, then $\M_t(A_t;\theta) \le \Mh_t + \sum_{i\in A_t} \delta_i \log(c_i/\eta_i)$. See Appendix~\ref{app:pred-proxy} for the full derivation and proof.
\paragraph{Selection proxy:} Let $h_i = H_q(x_i \mid X_t)$ denote the data entropy and, for any entropy vector $u$, let $B_S(u) = \sum_{i\in S} u_i - \max_{i\in S} u_i$. Since the joint entropy of a set is at least its largest marginal entropy, the selection error obeys a universal dependence bound:
\begin{equation}
\J_t(\Set_t) \le B_{\Set_t}(h)
\label{eq:core}
\end{equation}
The data entropies $h_i$ are unavailable, so we evaluate the bound under the model:
\begin{equation}
\Jh_t = B_{\Set_t}(g) = \textstyle\sum_{i\in\Set_t} g_i - \max_{i\in\Set_t} g_i
\label{eq:jhat}
\end{equation}
so that $\J_t(\Set_t) \le \Jh_t + \sum_i \varepsilon_i - \min_i \varepsilon_i$ whenever $|h_i - g_i| \le \varepsilon_i$ on $\Set_t$. See Appendix~\ref{app:selection-proxy} for full derivation and proof.

Following Eq.~\ref{eq:generation_error}, we define the per-step \emph{generation proxy} $\Gh_t = \Mh_t + \Jh_t$ and its cumulative value $\Gh^{t_0} = \sum_{t \le t_0} \Gh_t$ over the first $t_0$ steps or the full trajectory. Since an ideal scheduler has zero generation error, we expect configurations with lower cumulative $\Gh$ to have higher evaluation scores. A lower value of either sub-error ($\Mh_t$ or $\Jh_t$) alone need not have higher evaluation scores.

\subsection{Validating the Proxies using a Synthetic Data Generator}
\label{sec:proxy-validation}
To validate the proxies ($\Mh_t$ and $\Jh_t$), we assessed how well they correlated with their corresponding oracle errors ($\M_t$ and $\J_t$) across different schedulers using  synthetic data for which the oracle errors could be computed. we use probabilistic context-free grammar (PCFG) over a small C-like language (48 terminals, 64--127 token length input sequences) as our synthetic data generator. 
We pretrain a $327M$ parameters LLaDA-style MDLM on 1 billion grammar tokens with the independent-masking objective~\citep{nie2026large}, decode the held-out samples using each scheduler, then rerun every trajectory to calculate the oracle errors.

Because the proxies will be used to compare schedulers (RQ3), we evaluated whether proxies order schedulers the same way the oracle errors do. After $t_0$ steps, we rank the schedulers still decoding by each proxy and by its oracle error, both normalised by the committed fraction $f$, and report their Spearman correlation $\rho_s$ (Table~\ref{tab:proxy-validation}). $\Jh/f$ ranks schedulers like the oracle selection error at every prefix ($\rho_s$ from 0.70 to 0.89). $\Gh/f$ ranks them like the oracle generation error while decoding is in progress ($\rho_s$ from 0.89 to 0.94), over the full trajectory, its agreement falls to 0.49, as does that of $\Mh/f$ (0.43). The proxies therefore rank schedulers as the oracle errors do in the regime where we use them, which justifies comparing configurations by proxies in the rest of the paper. See Appendix~\ref{app: synthetic} for further details on synthetic data generation, training and computation of oracle errors.
\begin{table}[t]
\centering
\small
\setlength{\tabcolsep}{3.5pt}
\begin{tabular}{@{}lcccc@{}}
\toprule
$t_0$ & $n$ & $\rho_s(\Mh/f,\,\M/f)$ & $\rho_s(\Jh/f,\,\J/f)$ & $\rho_s(\Gh/f,\,\mathcal{G}/f)$ \\
\midrule
8 & 6 & 0.82 & 0.71 & 0.94 \\
16 & 6 & 0.72 & 0.77 & 0.89 \\
32 & 5 & 0.94 & 0.70 & 0.90 \\
Full & 6 & 0.43 & 0.89 & 0.49 \\
\bottomrule
\end{tabular}
\caption{Spearman correlation (higher is better) across the $n$ schedulers still decoding at $t_0$ between cumulative proxies and oracle errors, both normalised by $f$.}
\label{tab:proxy-validation}
\end{table}
\subsection{How Do Prediction and Selection Errors Influence Performance Across Different Configurations?}
\label{sec:channels}
\begin{figure}
    \centering
    \includegraphics[width=1\linewidth]{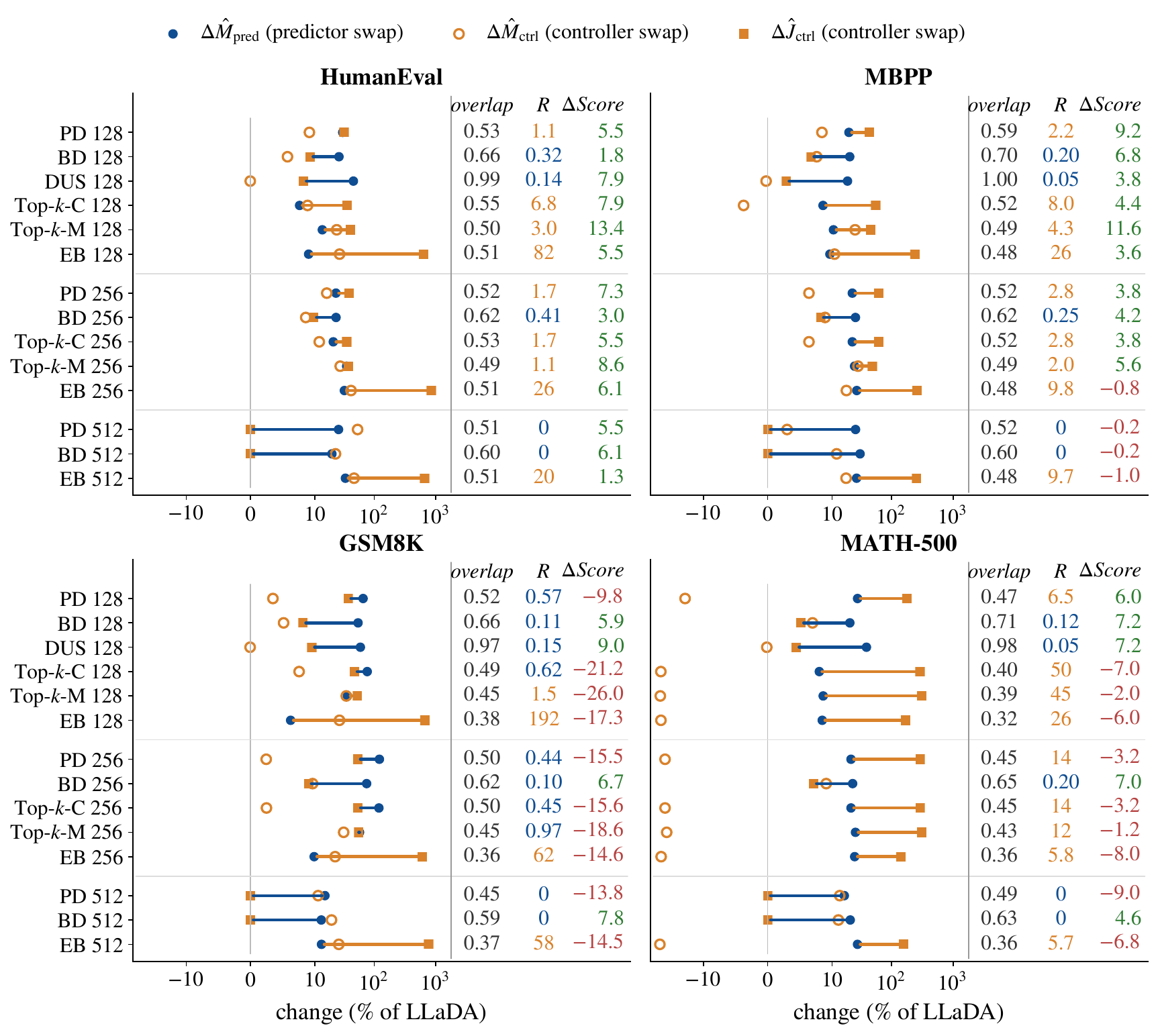}
    \caption{Trajectory-matched swap from LLaDA to LLaDA-1.5 across 56 configurations with rows grouped by scheduler and step budget $T$ depicting $\Delta\Mh^{\mathrm{pred}}$, $\Delta\Mh^{\mathrm{ctrl}}$ and $\Delta\Jh^{\mathrm{ctrl}}$. Columns show selection sets overlap, $R$, and the difference between LLaDA-1.5 and LLaDA evaluation score. At $T{=}512$, PD and BD commit one token per step, so $\Delta\Jh^{\mathrm{ctrl}}=0$ and $R=0$.}
\label{fig:channel_decomposition}
\end{figure}

A model affects the scheduler in two distinct roles. As \emph{controller}, it provides the scores such as confidence and entropy that determine which token positions the scheduler selects from the partially revealed sequence state $X_t$: $S_t=\phi(X_t,p_\theta(\cdot\mid X_t))$. As \emph{predictor}, it provides the marginal predictions used to unmask tokens at those token positions. Differences in scheduler performance between two models can arise from either role. An end-to-end comparison between two configurations cannot isolate their effects because the configurations might have different intermediate states $X_t$. To understand the affects model-scheduler coupling on prediction and selection, we decode with a reference model $\theta$, replay its trajectory, and substitute a second model $\theta'$ into one role at a time at each step. At state $X_t$, let $S_\theta$ and $S_{\theta'}$ denote the token positions selected for unmasking with $\theta$ and $\theta'$ as controller, respectively. Let $\mathcal{M}_X(S;\theta)$ and $\mathcal{J}_X(S)$ denote the prediction and selection errors, respectively, when committing $S$ with $\theta$ as predictor. These substitutions yield three changes using the proxies $\Mh$ and $\Jh$ (\S\ref{sec:proxies}) with $\theta=$ LLaDA and $\theta'=$ LLaDA-1.5:
\begin{subequations}\label{eq:channels}
\begin{align}
\Delta\Mh^{\mathrm{pred}} &= \Mh_X(S_{\theta};\theta')-\Mh_X(S_{\theta};\theta),\label{eq:channels_pred}\\
\Delta\Mh^{\mathrm{ctrl}} &= \Mh_X(S_{\theta'};\theta)-\Mh_X(S_{\theta};\theta),\label{eq:channels_ctrl_M}\\
\Delta\Jh^{\mathrm{ctrl}} &= \Jh_X(S_{\theta'})-\Jh_X(S_{\theta}).\label{eq:channels_ctrl_J}
\end{align}
\end{subequations}
Swapping the predictor affects only how token positions are filled, whereas swapping the controller affects which token positions are selected and can therefore change both errors.  For each proxy, we report the change as a percentage of LLaDA’s value. We quantify agreement between the selection sets of two models by computing the Jaccard overlap (selection overlap) of $S_\theta$ and $S_{\theta'}$.

Figure~\ref{fig:channel_decomposition} shows that swapping predictors changes prediction error by a median 23--26\% across schedulers. Swapping controllers changes selection error by a median 102\% under PD, Top-$k$, and EB (overlap .32--.59), versus 6\% under DUS and BD (overlap .62--1.00). In all 36 configurations of the first group, the controller swap affects prediction error less than selection error. To account for the proxies' different scales, we use $R=(\Delta\Jh^{\mathrm{ctrl}}/\Jh)/(\Delta\Mh^{\mathrm{pred}}/\Mh)$, with $R>1$ indicating greater differences in selection than in prediction. $R>1$ in 31 of 36 configurations under PD, Top-$k$, and EB (median 6.2; exceptions: PD and Top-$k$ on GSM8K), but in none of the 12 under DUS and BD. $R$ falls as overlap rises (Spearman $\rho=-0.77$). This explains the RQ1 reversal: LLaDA-1.5 wins in 15 of 16 configurations with similar selections (DUS and BD) but loses in all GSM8K and 9 of 10 MATH-500 configurations with less overlap (PD, Top-$k$, and EB). Even a stronger model can lose when it chooses positions. Scheduler choice should therefore be model-specific and can be made at test time using the decoding proxies (RQ3).
\section{RQ3: How can Mitigate High Prediction and Selection Errors for Compute Efficiency or Performance?}
\label{sec:rq3}
\S\ref{sec:rq2} showed that the proxy $\Gh$ becomes informative after only a few decoding steps. We use this to make decoding choices at test time, in two complementary ways. \emph{Early scheduler selection} (\S\ref{sec:scheduler_selection}) runs several schedulers for a few steps and completes only the one with the lowest $\Gh$, removing the need to fix a scheduler in advance, which RQ1 showed depends on the model and task, at a fraction of the cost of running every scheduler. \emph{Proxy-guided test-time decoding} (\S\ref{sec:rq3_proxy-guided}) applies the same idea to sampled trajectories of a single scheduler, using only the model's own signals rather than a verifier or reward model.

\subsection{Early Scheduler Selection}
\label{sec:scheduler_selection}
\begin{figure}
    \centering
    \includegraphics[width=1\linewidth]{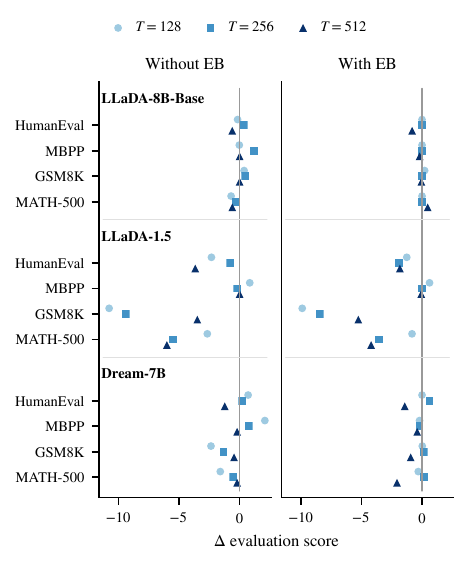}
    \caption{Early scheduler selection at $t_0{=}8$: Difference in evaluation score of proxy selection and best scheduler in hindsight, averaged over scheduler subsets without and with EB.}
\label{fig:selection-p8}
\end{figure}
RQ1 showed that no single scheduler is best: the best one changes with the model, the task, and the budget. Fixing a scheduler offline therefore requires evaluating every candidate on labelled data for each model and task, and still applies one choice to all inputs. Our proxies allow this choice to be made per input at test time: we run each candidate scheduler for the first few steps, estimate the generation error $\Gh$ of each partial trajectory, and complete only the one with the lowest value. This consistently improves over a randomly chosen scheduler and recovers most of the gap to the best scheduler in hindsight, at times exceeding it.

\paragraph{Protocol:} For an input $x$ and a set of candidate schedulers $\mathcal{S}$, we run every $s\in\mathcal{S}$ for $t_0$ steps and keep
\begin{equation}
s^*(x)=\arg\min_{s\in\mathcal{S}}\;\hat{\mathcal{G}}^{(t_0)}_s(x)\,/\,f^{(t_0)}_s(x),
\label{eq:routing}
\end{equation}
where $\hat{\mathcal{G}}^{(t_0)}_s$ is the generation proxy accumulated over the first $t_0$ steps and $f^{(t_0)}_s$ is the fraction of positions committed by then, so that schedulers committing at different rates are compared fairly. We stop the other trajectories and complete only $s^*$. \emph{Compute saved} is the share of forward passes avoided relative to completing every scheduler in $\mathcal{S}$.
\begin{table*}[t]
\centering
\footnotesize
\setlength{\tabcolsep}{2.4pt}
\resizebox{\textwidth}{!}{%
\begin{tabular}{@{}ll rr rrrrr r @{\hspace{14pt}} ll rr rrrrr r@{}}
\toprule
 & & & & \multicolumn{5}{c}{Lowest $\Gh/f$ after $t_0$} & & & & & & \multicolumn{5}{c}{Lowest $\Gh/f$ after $t_0$} & \\
\cmidrule(lr){5-9}\cmidrule(lr){15-19}
Task & Scheduler & Random & Det & 4 & 8 & 16 & 32 & 64 & Full & Task & Scheduler & Random & Det & 4 & 8 & 16 & 32 & 64 & Full \\
\midrule
\multirow{6}{*}{HE} & PD & 33.1 & 34.1 & 32.3 & \textbf{34.2} & 32.3 & 32.3 & \textbf{34.2} & 31.1 & \multirow{6}{*}{GSM8K} & PD & 69.7 & 69.6 & 69.5 & 70.1 & 70.4 & 70.6 & \textbf{72.3} & 69.8 \\
 & BD & 32.8 & 32.9 & 31.7 & 32.9 & 31.7 & 30.5 & 31.7 & \textbf{33.5} &  & BD & 69.9 & 69.7 & 71.2 & 71.0 & 71.5 & 71.0 & \textbf{72.5} & 69.7 \\
 & Top-$k$-C & 23.7 & 25.0 & 27.4 & 28.7 & \textbf{31.7} & 31.1 & 27.4 & 23.8 &  & Top-$k$-C & 63.3 & 65.6 & 66.5 & 66.0 & 69.0 & \textbf{72.0} & 69.6 & 62.7 \\
 & Top-$k$-M & 13.4 & \textbf{26.8} & 16.5 & 19.5 & 18.9 & 22.0 & 18.9 & 17.1 &  & Top-$k$-M & 46.6 & \textbf{64.7} & 51.1 & 54.6 & 57.0 & 61.0 & 57.3 & 46.9 \\
 & DUS & 3.8 & \textbf{12.8} & 6.7 & 7.3 & 7.3 & 6.1 & 4.3 & 4.9 &  & DUS & 43.9 & \textbf{61.3} & 52.8 & 55.8 & 58.6 & 54.4 & 42.8 & 40.5 \\
 & EB & 28.7 & 31.7 & 30.5 & 31.7 & 26.2 & \textbf{32.3} & 31.1 & 29.9 &  & EB & 69.4 & 69.0 & 68.5 & 69.2 & 70.7 & 71.3 & \textbf{71.8} & 71.7 \\
\midrule
\multirow{6}{*}{MBPP} & PD & 39.0 & 39.6 & 39.4 & 40.6 & \textbf{41.0} & 39.4 & 40.0 & \textbf{41.0} & \multirow{6}{*}{M500} & PD & 29.2 & \textbf{33.2} & 27.0 & 26.6 & 26.8 & 30.4 & 30.6 & 26.4 \\
 & BD & 38.9 & 40.2 & 38.6 & 39.4 & 40.6 & 39.8 & 40.0 & \textbf{40.8} &  & BD & 29.8 & \textbf{31.4} & 28.6 & 27.4 & 29.2 & 29.4 & 30.6 & 27.2 \\
 & Top-$k$-C & 28.9 & 29.8 & 32.0 & 32.4 & 32.8 & \textbf{36.6} & 34.4 & 31.6 &  & Top-$k$-C & 25.0 & 25.6 & \textbf{27.0} & 24.6 & 26.2 & 26.6 & 26.2 & 23.2 \\
 & Top-$k$-M & 16.9 & \textbf{30.2} & 19.6 & 21.0 & 25.0 & 26.6 & 22.6 & 18.4 &  & Top-$k$-M & 15.4 & \textbf{24.8} & 17.4 & 17.6 & 20.0 & 22.4 & 16.0 & 10.6 \\
 & DUS & 7.3 & \textbf{29.2} & 9.8 & 13.2 & 12.8 & 9.6 & 7.2 & 6.6 &  & DUS & 7.8 & \textbf{18.2} & 9.8 & 11.8 & 14.8 & 11.8 & 7.2 & 7.0 \\
 & EB & 31.8 & 33.0 & 32.6 & 31.6 & 31.2 & 31.2 & \textbf{33.2} & 31.6 &  & EB & 28.8 & \textbf{29.4} & 29.0 & 29.2 & 28.0 & \textbf{29.4} & \textbf{29.4} & 29.0 \\
\bottomrule
\end{tabular}}
\caption{Evaluation scores (\%) for proxy-guided test-time scaling across $24$ configurations. \textbf{Bold} indicates the highest score in each row and \textbf{Random} denotes expected score when a trajectory is selected uniformly at random whereas \textbf{Det} denotes scores obtained by deterministic unmasking with the same configuration. \emph{Full} indicates trajectory selection after complete generation of all $K=8$ trajectories. Budgets: $T{=}512$ for PD and BD, $256$ for Top-$k$-C and Top-$k$-M, and $128$ for DUS and EB.}
\label{tab:rq3-test-time}
\end{table*}
\paragraph{Scheduler subsets:} The candidate set is a deployment choice, so instead of one fixed pool we evaluate every subset of at least two schedulers among those run at each budget: six at $T{=}128$, five at $256$ (all but DUS), and three at $512$ (PD, BD, and EB). We split subsets by whether they contain EB, the strongest scheduler, which is the best in $86\%$ of the subsets that contain it. With EB, routing mainly has to find EB; without it, no scheduler dominates and the choice must be made per input. This gives 38 subsets without EB and 49 with EB for each model and task. We compare with \emph{random} routing, which picks one scheduler uniformly before decoding and therefore scores the mean accuracy of the subset, and with the \emph{best score}, the best single scheduler of the subset chosen on the test set, an oracle that cannot be deployed. We average over the subsets of each model, task, and budget, and then over these configurations.
\begin{figure}
    \centering
    \includegraphics[width=1\linewidth]{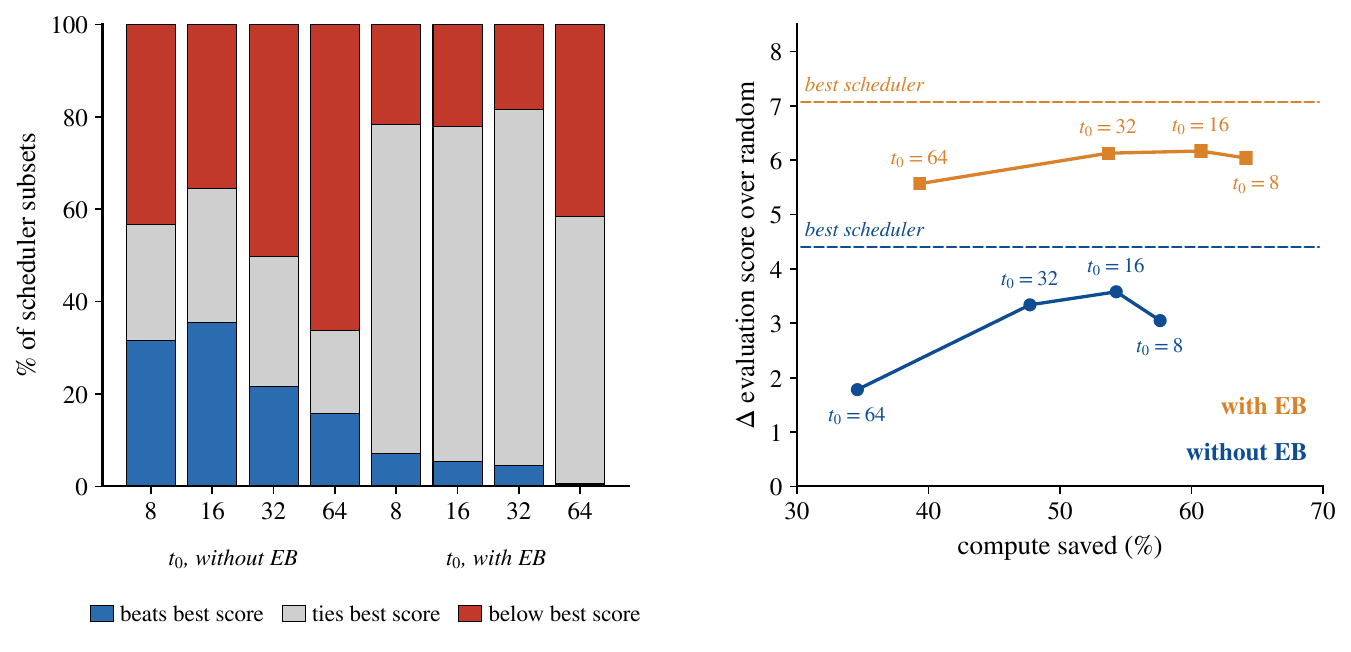}
    \caption{(Left): share of scheduler subsets where proxy selection beats, ties (within $0.5\%$), or falls below the best scheduler in hindsight. (Right): gain over a random scheduler against compute saved, averaged over subsets; dashed: gain of the best scheduler.}
    \label{fig:selection-prefix}
\end{figure}
\paragraph{Results:} Proxy routing recovers most of the best scheduler's gain while completing only one scheduler (Figure~\ref{fig:selection-prefix}). At $t_0{=}8$, it improves over random routing in $27$ of $36$ configurations without EB and $31$ of $36$ with EB, recovering $69\%$ and $85\%$ of the best scheduler's gain over random ($3.1$ of $4.4$ and $6.0$ of $7.1$ points) while saving 58\% and 64\% of forward passes. Per subset, the outcome depends on EB: without EB, routing beats the best scheduler in $32\%$ of subsets, because it can switch schedulers from one input to the next; with EB, it ties in $71\%$, because it mostly selects EB. The shortfalls concentrate on LLaDA-1.5 for GSM8K and MATH-500, where routing falls $0.8\%$ to $10.8\%$ below the best scheduler (Figure~\ref{fig:selection-p8}); for LLaDA-8B-Base and Dream-7B it is within $0.4\%$. These are also the configurations where LLaDA-1.5's selections diverge from LLaDA's (\S\ref{sec:channels}). Longer prefixes help little: recovery peaks at $t_0{=}16$--32 (76--81\% without EB, 87\% with EB) and drops at $t_0{=}64$ ($41\%$ and $79\%$), where only $35\%$ to $9\%$ of compute is saved. A prefix of $8$ steps thus gives nearly the best routing at the lowest cost.
\subsection{Proxy Guided Test-Time Scaling}
\label{sec:rq3_proxy-guided}
A stochastic scheduler can yield diverse outputs when its predictions are sampled rather than taken greedily(~\ref{def:scheduler}), and these outputs vary widely in quality. Choosing among them usually requires a verifier~\cite{cobbe2021trainingverifierssolvemath, snell2024scalingllmtesttimecompute}, a reward model~\cite{lightman2023lets}, or completing every sample which is computationally expensive. Our proxies offer an alternative: we run several sampled trajectories for the first $t_0$ steps, estimate the generation error $\Gh^{t_0}$ of each trajectory over those steps, and continue only the trajectory with the lowest value. This improves over performance of deterministic unmasking of the same scheduler and choosing a trajectory at random in most configurations.

\paragraph{Protocol:} For each input sequence $x$, we sample $K=8$ trajectories with the same model (LLaDA), scheduler, temperature (0.7), and step budget $T$. After a common prefix of $t_0$ steps, we select
\begin{equation}
    i_x^{*}=\arg\min_{i\in\{1,\ldots,K\}}\frac{\Gh_{x,i}^{(t_0)}}{f_{x,i}^{(t_0)}}
    \label{eq:rq3-answer-selection}
\end{equation}
and complete only $i_x^{*}$, where $\hat{\mathcal{G}}^{(t_0)}_{x,i}$ is the generation proxy accumulated over the first $t_0$ steps and $f^{(t_0)}_{x,i}$ is the fraction of positions committed by then.  We compare the performance with two baselines: \emph{random} selection, whose expected evaluation score is $N^{-1}\sum_x c_x/K$ when $c_x$ of the $K$ trajectories for input sequences $x$ are correct and $N$ is the number of input sequences, and \emph{deterministic} decoding, the scheduler's usual run at the same configuration (Table~\ref{tab:performance}). 

\paragraph{Results} The scheduler largely determines whether proxy-guided selection outperforms deterministic unmasking (Table~\ref{tab:rq3-test-time}). Top-$k$-C gains the most: selection performs better in 19 of its $20$ task-prefix pairs, with average gains ranging from $1.4\%$ to $5.1\%$. PD, BD, and EB remain within roughly $2\%$ of deterministic unmasking and outperform it on average only at $t_0{=}64$. Neither DUS nor Top-$k$-M ever outperforms deterministic unmasking.

Among the tasks, GSM8K gains the most from proxy-guided selection: it outperforms deterministic decoding for four of six schedulers at each $t_0\geq8$. MATH-500 gains the least, with selection winning for at most one scheduler. Across prefixes, the number of configurations where proxy-guided selection wins rises from $5$ of $24$ at $t_0{=}4$ to $10$ at $t_0{=}64$. With DUS and Top-$k$-M excluded, proxy-guided selection ties deterministic decoding through $t_0{=}16$ and leads by $0.9\%$ from $t_0{=}32$ onward. By contrast, selecting only after generation finishes trails deterministic decoding by 5.5 points and performs no better than choosing a trajectory at random ($33.1\%$ vs.\ $33.2\%$), indicating that the proxy ranks trajectories more effectively during decoding than afterward.
\section{Conclusion}
\label{sec:conclusion}
Scheduler quality in MDLMs depends jointly on the model, task, and decoding budget. Our decomposition separates the error of predicting tokens from the error of selecting which positions to reveal together; oracle validation and history-matched interventions identify position selection as the main source of model--scheduler interaction, as models that select different positions under the same scheduler diverge in score. Because the proxies for both errors are observable early in decoding, they support test-time adaptation: choosing a scheduler per input after a few steps recovers 69--85\% of the best scheduler's gain over a random choice while saving 58--64\% of the compute of running every scheduler, and choosing among sampled trajectories exceeds deterministic decoding by up to 6.8 points where sampling is cheap. These results motivate treating the model and scheduler as a coupled system and adapting decoding from early generation-time signals.
\section{Limitations}
\label{sec: limitations}
Our study includes three MDLMs, six schedulers, four downstream benchmarks, and generation lengths of up to 512 tokens. These results may not transfer directly to other model families, languages, longer or shorter generations, learned schedulers, or open-ended generation settings. Exact prediction and selection errors measurements are available only for the synthetic data we have generated with a pre-defined grammar. For natural-language tasks, the proposed proxy metrics rely on model confidence and entropy and thus reflect any calibration errors in the model. The state-matched intervention likewise considers only a single model pair LLaDA and LLaDA-1.5 under fixed reference trajectories, and therefore does not account for all effects that may arise once trajectories diverge. In addition, NFE does not reflect hardware-dependent latency, memory usage, or costs of parallel execution.
\section{Ethical Considerations}
\label{sec: ethics}
This work studies inference-time unmasking schedulers for publicly available MDLMs and benchmarks and does not collect new personal or sensitive data. Proxies introduced in this work estimate decoding errors, not factuality, fairness, toxicity, or security. Proxy-guided selection can also fail or amplify model biases and should not be treated as a reliability guarantee, particularly in high-stakes applications. Human oversight and task-specific safety evaluation remain necessary. Evaluating multiple decoding trajectories increases computational costs. We also report NFE and investigate early stopping to make this trade-off transparent and reduce unnecessary inference. 
\section{Acknowledgments}
\label{sec: ack}
This work was supported in part by AMD through the provision of GPU compute credits on the AMD Developer Cloud, which materially accelerated our experiments and analyses. 
\bibliography{custom}
\appendix
\section{Decoding Trajectories}
\label{app:traces}

We release the full decoding trajectory of every input sequence over all steps across all configurations. A trajectory records one input sequence masked-diffusion decoding, restricted to the generation span. Each step stores which positions are still masked, a summary of the model's predictive distribution at every position, and the tokens committed. This is enough to rebuild every intermediate sequence, recompute task scores, and compute the proxies $\Mh_t$ and $\Jh_t$ (\S\ref{sec:proxies}) without rerunning the model.

\paragraph{Per-input fields:} For each input sequence, we store the prompt token ids (including left padding), the prompt length, the generation length, and the final generated sequence. We also store, for each generation position, the first step at which it was committed, along with wall-clock start and end times. For synthetic grammar sequences, we additionally store the sequence index, the number of visible prefix tokens, and the reference suffix.

\paragraph{Per-step fields:} At the start of each decoding step $t$ we store the set $z_t$ of generation positions that are still masked. From that step's model output we keep three values at every generation position $i$: the most likely token, the entropy $g_i$ of the predicted distribution (in nats), and the probability of the proposed token. With greedy decoding, the proposed token is the most likely token, so this probability equals $c_i$ in Eq.~\eqref{eq:mhat}. With temperature sampling, the proposed token is the sampled one, and we store its probability. We do not store full vocabulary distributions. Finally, we store the committed set $\Set_t$, i.e., the positions that are unmasked at this step and remain unmasked.

\paragraph{Validity checks:} We keep a trajectory only if it passes two checks. First, at every step, the committed set $\Set_t$ must equal the positions that are masked in $z_t$ but unmasked in $z_{t+1}$, and each committed token must appear at its position in the sequence at step $t{+}1$. Second, the number of stored steps must equal the number of scheduler commit steps, so that extra internal model calls do not inflate the step count used for NFE or for the prefix sums of $\Mh$ and $\Jh$.
\section{Training Objectives of MDLMs}
\label{app:model-training}
This section outlines how each model in our study is trained, helping us understand which conditional prediction problems each model encounters during training, since these shape the scores that schedulers read at inference to unmask tokens. None of the objectives below specifies an inference-time reveal policy, and none identifies the reveal order that minimises generation error.

\paragraph{Notation:} Let $x_0 = (x_0^1,\ldots,x_0^L)$ be a clean sequence drawn from the data distribution $q$, and let $\mathbf m$ be the mask token. For $t \in [0,1]$, the forward masking kernel $\kappa_t(\cdot\mid x_0)$ replaces each token independently with $\mathbf m$ with probability $t$, producing a corrupted sequence $x_t$ with masked positions $z_t = \{i : x_t^i = \mathbf m\}$. Unless stated otherwise, expectations are over $x_0 \sim q$, $t \sim \mathcal U[0,1]$, and $x_t \sim \kappa_t(\cdot\mid x_0)$.

\subsection{LLaDA: Masked-Diffusion Pretraining from Scratch}

\paragraph{Setup:} LLaDA~\citep{nie2026large} is an 8B-parameter model with bidirectional attention, pretrained from scratch on 2.3T tokens and then supervised fine-tuned on 4.5M prompt-response pairs.

\paragraph{Objective:} The mask predictor is trained only on masked positions:
\begin{equation}
\mathcal L_{\mathrm{LLaDA}}(\theta) = -\,\mathbb E\Bigl[\tfrac{1}{t}\textstyle\sum_{i\in z_t}\log p_\theta(x_0^i\mid x_t)\Bigr]
\label{eq:llada-loss}
\end{equation}

This loss upper-bounds the negative log-likelihood of the induced diffusion model:
\begin{equation}
-\mathbb E_{x_0\sim q}\log p_\theta(x_0) \le \mathcal L_{\mathrm{LLaDA}}(\theta)
\label{eq:llada-nll}
\end{equation}

Supervised fine-tuning applies the same loss to the response only, keeping the prompt unmasked.

\paragraph{Implication:} The mask ratio $t$ is drawn uniformly and every masked position carries the same weight ($\tfrac{1}{t}$) in the objective, so LLaDA is trained on a wide range of random masking patterns. However, nothing in objective specifies which positions should be revealed together at inference.

\subsection{LLaDA-1.5: Variance-Reduced Preference Optimisation}

\paragraph{Setup:} LLaDA-1.5~\citep{zhu2025llada15variancereducedpreference} starts from the instruction-tuned LLaDA model and is further trained on preference data. It is not a separately pretrained model. Each training example consists of a prompt $x$, a preferred response $y_w$, and a rejected response $y_l$.

\paragraph{Objective:} Preference training increases the probability of preferred responses relative to rejected ones, measured against a frozen copy of the starting model, $\pi_{\mathrm{ref}}$, so that the trained model $\pi_\theta$ does not drift too far from it~\citep{rafailov2024directpreferenceoptimizationlanguage}. This requires the log-probability of a whole response, which an MDLM cannot compute exactly. Eq.~\eqref{eq:llada-nll} shows that the negative masked-token loss is a lower bound on this log-probability, so LLaDA-1.5 uses that bound in its place. For model $\pi$, prompt $x$, and response $y$, we define this bound as
\begin{equation}
\mathcal B_\pi(y\mid x) = \mathbb E_{t,\,y_t}\Bigl[\tfrac{1}{t}\textstyle\sum_{i\in z_t}\log \pi(y^i\mid y_t, x)\Bigr]
\label{eq:llada1_5-bound}
\end{equation}
This is the negative of the loss in Eq.~\eqref{eq:llada-loss} applied to a single response, so by Eq.~\eqref{eq:llada-nll}, $\mathcal B_\pi(y\mid x) \le \log\pi(y\mid x)$. We write $\Delta_y = \mathcal B_{\pi_\theta}(y\mid x) - \mathcal B_{\pi_{\mathrm{ref}}}(y\mid x)$ for how much the trained model has raised this bound relative to the reference. The loss is
\begin{equation}
\mathcal L_{\mathrm{VRPO}} = -\,\mathbb E\log\sigma\bigl(\beta\,(\Delta_{y_w} - \Delta_{y_l})\bigr)
\label{eq:llada1_5-loss}
\end{equation}
where $\sigma$ is the sigmoid function and $\beta > 0$ controls how strongly the model is pushed away from the reference. Minimising this loss makes $\Delta_{y_w}$ larger than $\Delta_{y_l}$, so the trained model favours preferred responses.

\paragraph{Implication:} This training changes the model's predictions only through whole-response preference comparisons. It does not train any rule for choosing which positions to reveal. Any change in what tokens a scheduler selects therefore comes indirectly, through shifts in the model's confidence and entropy.

\subsection{Dream-7B: Masked-Diffusion Pretraining with Autoregressive Initialisation}

\paragraph{Setup:} Dream-7B~\citep{ye2025dream7bdiffusionlarge} is initialised from Qwen2.5~\citep{qwen2025qwen25technicalreport} and further trained as an MDLM on 580B tokens. To keep the predictive alignment of the autoregressive checkpoint, Dream retains the shift operation, so hidden state $h_i$ predicts position $i{+}1$, while attention is changed from causal to bidirectional.

\paragraph{Objective:} Dream starts from the same masked-token loss as LLaDA (Eq.~\eqref{eq:llada-loss}), in which every masked position receives the same weight $1/t$. Context-adaptive noise rescheduling (CART) replaces this shared weight with a per-position weight $w_n$ that depends on how much visible context surrounds position $n$:
\begin{equation}
\mathcal L_{\mathrm{CART}}(\theta) = -\,\mathbb E\Bigl[\textstyle\sum_{n\in z_t} w_n \log p_\theta(x_0^n\mid x_t)\Bigr]
\label{eq:dream-cart}
\end{equation}
\begin{equation}
w_n = \tfrac{1}{2}\textstyle\sum_{i\notin z_t} \rho\,(1-\rho)^{|n-i|-1}
\label{eq:dream-cart-weight}
\end{equation}
The sum in Eq.~\ref{eq:dream-cart-weight} runs over the visible positions $i$, and each visible token contributes a weight that decays geometrically with its distance from $n$. A masked position therefore gets a larger weight when more visible tokens lie close to it. The parameter $\rho\in(0,1]$ sets the rate of decay: a smaller $\rho$ lets distant tokens contribute more, while a larger $\rho$ concentrates the weight on nearby tokens. During supervised fine-tuning, Dream again masks only the response.

\paragraph{Implication.} CART reweights masked-token losses according to the visible context, which can affect conditional calibration and positional sensitivity. Equations~\eqref{eq:dream-cart} and~\eqref{eq:dream-cart-weight} still define a denoising objective, not an optimal reveal order.
\section{Proof: Decomposition of Generation Error}
\label{app:generation error}

Let $x=(x_1,\ldots,x_L)$ be distributed according to $q$ over a finite vocabulary. At time $t$, the history $X_t=((\Set_s,x_{\Set_s}))_{s<t}$ records precisely which positions have been revealed so far and their corresponding values. Given this history, a scheduler $\phi$ selects a subset of the masked positions. We denote its conditional distribution by
\begin{equation}
\pi_{\theta,\phi}(\Set_t\mid X_t)
:=\Pr\!\left[\phi\bigl(X_t,p_\theta(\cdot\mid X_t)\bigr)=\Set_t\right]
\label{eq:scheduler-kernel}
\end{equation}
If the scheduler is deterministic, the distribution collapses to a point mass.

\paragraph{Step 1: Joint distributions over tokens and schedulers:}
Write $z=(\Set_1,\dots,\Set_T)$ and $\pi(\Set_t\mid X_t)$ for the scheduling kernel with the
controller fixed. Define
\begin{align}
p_{\theta,\pi}(x,z)
&=\prod_{t=1}^T\left[
\pi(\Set_t\mid X_t)\prod_{l\in\Set_t}\pt(x_l\mid X_t)\right],\\
q_\pi(x,z)
&=\prod_{t=1}^T\left[
\pi(\Set_t\mid X_t)q(x_{\Set_t}\mid X_t)\right]
\label{eq:joint}
\end{align}
The same kernel appears in both distributions. Along any valid complete path, the product
of data conditionals telescopes to $q(x)$. For a fixed $x$, the policy probabilities sum to
one over paths, hence $\sum_z q_\pi(x,z)=q(x)$. Therefore
\begin{equation}
\KL{q(x)}{p_{\theta,\pi}(x)}
\le\KL{q_\pi(x,z)}{p_{\theta,\pi}(x,z)}
\label{eq:unmaksing_policy}
\end{equation}
For deterministic $\pi$, each $x$ determines a unique path $z_\pi(x)$ under both processes,
so the conditional distributions over paths coincide and equality holds. In particular,
\begin{align}
p_{\theta,\phi}(x) &= \textstyle\prod_t \prod_{l\in\Set_t} p_\theta(x_l\mid X_t), \notag\\
q(x) &= \textstyle\prod_t q(x_{\Set_t}\mid X_t)
\label{eq:factor}
\end{align}
where the histories and selected sets follow $z_\pi(x)$.

\paragraph{Step 2: Sequence KL as a sum over steps:}
Fix a step $t$ and abbreviate $q_t(\cdot) = q(\cdot\mid X_t)$ and $p_t(\cdot) = p_\theta(\cdot\mid X_t)$. For deterministic $\pi$, substituting Eq.~\eqref{eq:factor} into the sequence KL and conditioning on the history at each step gives
\begin{equation}
\KL{q}{p_{\theta,\pi}} = \textstyle\sum_t \mathbb E_{q,\pi}\bigl[D_t\bigr],
\label{eq:kl_sum}
\end{equation}
where $D_t$ is the error made at step $t$:
\begin{equation}
D_t = \KL{q_t(x_{\Set_t})}{\textstyle\prod_{l\in\Set_t} p_t(x_l)}.
\label{eq:kl_error}
\end{equation}
Here $\mathbb E_{q,\pi}$ means: draw $x\sim q$ and let the scheduler reveal its values step by step, following the path $z_\pi(x)$. Each $D_t$ depends on the realised history $X_t$.

\paragraph{Step 3: Split each step's error into two terms:}
Let $\tilde q_t(x_{\Set_t}) = \prod_{l\in\Set_t} q_t(x_l)$ be the product of the data marginals. Inserting $\tilde q_t$ into the log ratio of $D_t$ gives
\begin{align}
D_t &= \KL{q_t(x_{\Set_t})}{\tilde q_t(x_{\Set_t})} \notag\\
&\quad + \textstyle\sum_{l\in\Set_t} \mathbb E_{q_t}\Bigl[\log\frac{q_t(x_l)}{p_t(x_l)}\Bigr] \notag\\
&= \J_t(\Set_t) + \textstyle\sum_{l\in\Set_t} \KL{q_t(x_l)}{p_t(x_l)} \notag\\
&= \J_t(\Set_t) + \M_t(\Set_t;\theta).
\label{eq:generation_err_deriviation}
\end{align}
The second equality holds because each log ratio in the sum depends only on $x_l$, so its expectation under the joint $q_t(x_{\Set_t})$ equals its expectation under the marginal $q_t(x_l)$.
\section{RQ1: Experiment Setup and Other Results}
\label{app:exp_setup}

\subsection{Schedulers}
\paragraph{Shared settings:} All experiments were ran on AMD Instinct\textsuperscript{TM}\ MI300 GPUs and Nvidia H100 GPUs and all six schedulers decode greedily (temperature=0) except for proxy-guided test-time scaling (temperature $= 0.7$). The generation length $L$ is 512 tokens for all four benchmarks and 128 tokens for the synthetic data. Decoding stops early once an end-of-sequence (EOS) token has been committed and every position before it is unmasked. For LLaDA-1.5, the EOS and end-of-turn (EOT) logits are removed before computing confidence scores.

\paragraph{Pure Diffusion (PD) and Block Diffusion (BD):} Both schedulers commit the most confident masked positions at each step, with per-step counts $k_i$ that sum to the block length and differ by at most one, i.e., roughly $L/T$ tokens per step. PD treats the whole generation window as a single block, so at $T$ equal to the window length it commits one token per step. BD applies the same rule within contiguous 32-token blocks, decoded left to right, and splits the step budget evenly across blocks (e.g., a 512-token window at $T{=}512$ gets 32 steps per block); positions outside the active block stay masked.

\paragraph{Top-$k$ confidence (Top-$k$-C) and Top-$k$ margin (Top-$k$-M).} Both use a single block covering the whole window and commit $k{=}2$ masked positions at every step, or fewer if fewer remain. Top-$k$-C ranks positions by confidence, while Top-$k$-M ranks them by the margin between the largest and second-largest predicted probabilities. For both, $T$ is only an upper bound, and decoding stops once the generation window is completely unmasked.

\paragraph{Entropy-Bounded sampler (EB):} EB uses a single block and ranks masked positions by confidence. Going down this ranking, it keeps adding positions as long as $\sum_i g_i - \max_i g_i \le \gamma$ over the positions selected so far, where $g_i$ is the entropy at position $i$ and $\gamma{=}0.1$. The first position is always selected, so every step commits at least one token.

\paragraph{Dilated Unmasking (DUS):} DUS ignores $T$. It decodes blocks of 16 tokens from left to right. Within a block, the positions revealed at each step follow a fixed dilated pattern with base 2: positions spaced 8 apart, then 4, then 2, then 1, giving four commit steps per block. After each stride, any just-committed token whose confidence is below $0.1$ is masked again. 
\begin{figure}
    \centering
\includegraphics[width=1\linewidth]{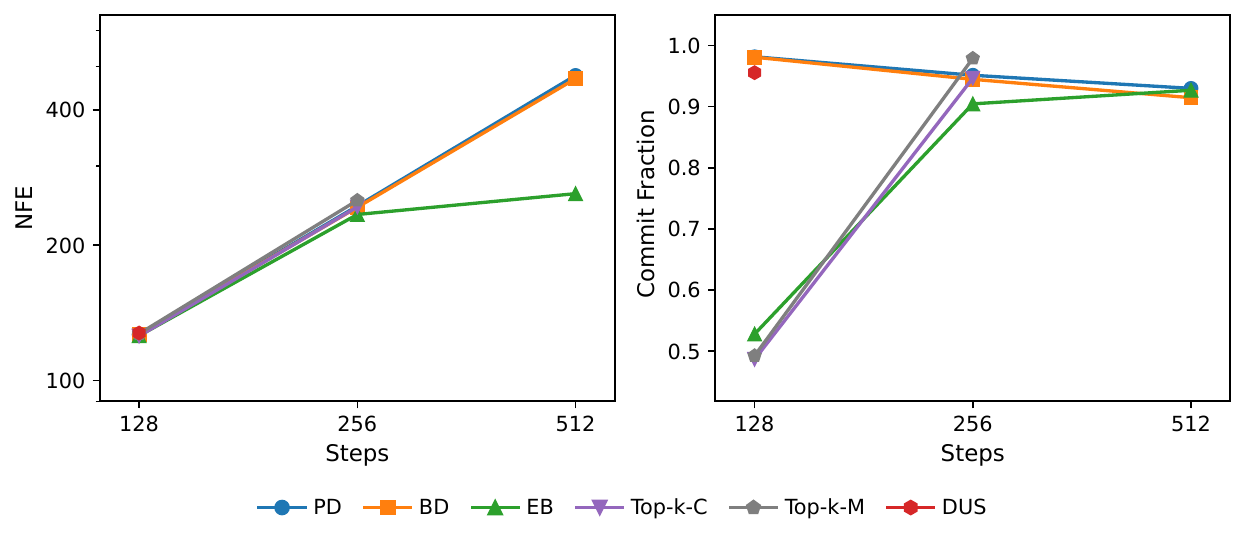}
    \caption{NFE (left) and commit fraction (right) for each scheduler as a function of the step budget, averaged over models and tasks.}
\label{fig:commit-nfe}
\end{figure}
\subsection{Benchmarks and Evaluation Metrics}
We evaluate on two code generation and two mathematical reasoning benchmarks. For code generation, we use HumanEval (HE)~\citep{chen2021evaluating}, 164 hand-written Python problems with unit tests, and MBPP~\citep{austin2021program}, a set of entry-level Python programming tasks. For mathematical reasoning, we use GSM8K~\citep{cobbe2021gsm8k}, grade-school word problems requiring multi-step arithmetic, and MATH500 (M500)~\citep{lightman2023lets}, a 500-problem subset of competition-level mathematics. We report \emph{pass@$k$} for coding benchmarks, where an output counts as correct if it passes all tests, and \emph{exact-match} of the final answer for mathematical reasoning benchmarks. Both metrics measure the fraction of outputs solved correctly evaluated over all input sequences of the task.
\subsection{Evaluation protocol}
We used the language model evaluation harness~\citep{eval-harness} with its default few-shot configuration for the benchmarks above. Generation stops when the allotted inference-step budget is reached, when every position has been unmasked, or when an EOS token appears with no masked positions before it. After stopping, we truncate the output at the first EOS token (if any) and then apply task-specific stop strings. As a result, any remaining [MASK] tokens are dropped during decoding, which effectively joins the adjacent committed tokens without substituting any new content. For LLaDA-1.5, since EOS generation is turned off, stopping relies solely on budget exhaustion or full unmasking.
\subsection{Number of Function Evaluations and Commit Fraction Across Configurations}
\label{app:nfe}
Figure~\ref{fig:commit-nfe} shows how schedulers spend their budget, using NFE and commit fraction $f$. PD and BD tie their reveal count to the budget, so their NFE grows almost linearly with $T$ (${\approx}470$ at $T{=}512$), whereas EB caps at about $260$; the PD and BD gains at $T{=}512$ thus cost roughly $1.8{\times}$ more forward passes. At $T{=}128$, EB commits only about half the window ($0.53$ vs.\ $0.98$ for PD and BD) yet is still best on $10$ of $12$ configurations, suggesting that \emph{which} tokens are committed matters more than \emph{how many}. 
\section{RQ2: Proxy Derivations and Other Experiments}
\label{app:rq2}

\subsection{Proxy Derivations}
\label{app:proxy-proofs}

Fix a step $t$ and its history $X_t$, and drop $t$ from the notation. For a position $i$, let $p_i(\cdot) = p_\theta(\cdot\mid X_t)$ be the model's marginal and $q_i(\cdot) = q(\cdot\mid X_t)$ the data marginal. $\hat x_i = \arg\max_v p_i(v)$ is the model's most likely token, $c_i = p_i(\hat x_i)$ is its probability, $g_i = H(p_i)$ is the model entropy, and $h_i = H(q_i)$ is the data entropy.

\subsubsection{Prediction Proxy}
\label{app:pred-proxy}
\begin{lemma}\label{lem:conf-ent}
$-\log c_i \le g_i$. Moreover, if $q_i$ puts all its mass on $\hat x_i$, then $\KL{q_i}{p_i} = -\log c_i$.
\end{lemma}

\begin{proof}
Since $c_i$ is the largest probability, $p_i(v) \le c_i$ for every token $v$ in the vocabulary, and hence $-\log p_i(v) \ge -\log c_i$. Averaging over $v$ under $p_i$ gives
\[
g_i = \textstyle\sum_v p_i(v)\,\bigl(-\log p_i(v)\bigr) \ge -\log c_i .
\]

If $q_i$ puts all its mass on $\hat x_i$, the KL sum has a single nonzero term:
\[
\KL{q_i}{p_i} = 1\cdot\log\frac{1}{p_i(\hat x_i)} = -\log c_i . 
\]
\end{proof}

A consequence is that the entropy gate $g_i \le \tau$ in Eq.~\eqref{eq:mhat} keeps only commitments with $c_i \ge e^{-\tau}$, i.e., confident predictions.

\begin{lemma}\label{lem:mhat-bound}
Let $A = \{i : g_i \le \tau\}$ be the gated set. Suppose that for every $i \in A$, (i) the data assigns mass $q_i(\hat x_i) \ge 1-\delta_i$ to the model's confident token, and (ii) the model assigns $p_i(v) \ge \eta_i > 0$ to every token $v$ with $q_i(v) > 0$. Then
\[
\M(A;\theta) \le \Mh + \textstyle\sum_{i\in A} \delta_i \log(c_i/\eta_i).
\]
\end{lemma}

\begin{proof}
For $i \in A$ and let $\delta_i' = 1 - q_i(\hat x_i) \le \delta_i$. Split the KL into the term for $\hat x_i$ and the remaining terms:
\begin{align*}
\KL{q_i}{p_i} &= q_i(\hat x_i)\log\tfrac{q_i(\hat x_i)}{c_i} \\
&\quad + \textstyle\sum_{v\ne\hat x_i} q_i(v)\log\tfrac{q_i(v)}{p_i(v)}.
\end{align*}
Since $q_i(\cdot) \le 1$, the first term is at most $(1-\delta_i')(-\log c_i)$. By (ii), each remaining summand is at most $q_i(v)(-\log\eta_i)$, so the remaining terms total at most $\delta_i'(-\log\eta_i)$. Together,
\[
\KL{q_i}{p_i} \le -\log c_i + \delta_i'\log(c_i/\eta_i).
\]
Since $\hat x_i$ has positive data mass, $\eta_i \le c_i$, so $\log(c_i/\eta_i) \ge 0$ and $\delta_i'$ can be replaced by $\delta_i$. Summing over $i \in A$ and using $\Mh = \sum_{i\in A} -\log c_i$ gives the claim.
\end{proof}
\begin{figure*}[t]
\centering
\includegraphics[width=\textwidth]{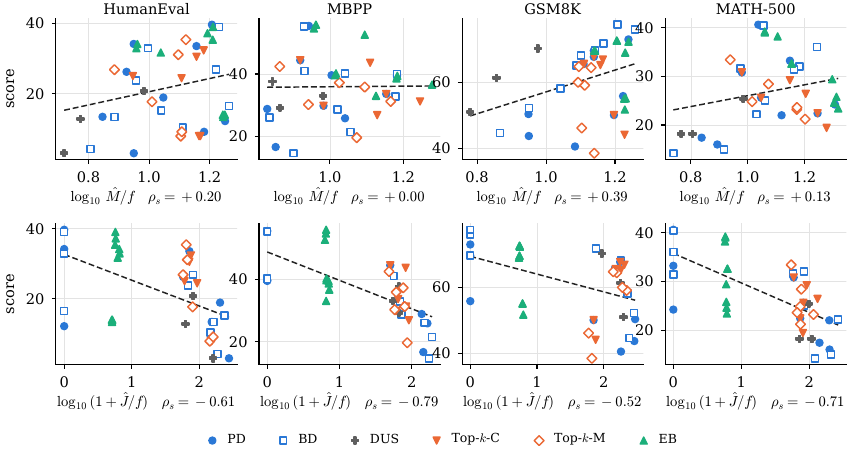}
\caption{Evaluation score against $\Mh/f$ (top) and $\Jh/f$ (bottom) over the full trajectory ($\tau{=}1$), for the 42 configurations of each task.}
\label{fig:app-components}
\end{figure*}
\subsubsection{Selection Proxy}
\label{app:selection-proxy}

\begin{lemma}\label{lem:core}
For any set $S$, $\J(S) \le B_S(h) = \sum_{i\in S} h_i - \max_{i\in S} h_i$.
\end{lemma}

\begin{proof}
$\J(S)$ is the total correlation of $q(x_S\mid X)$, so $\J(S) = \sum_{i\in S} h_i - H_q(x_S\mid X)$. The joint entropy of a set of variables is at least the entropy of any single one, so $H_q(x_S\mid X) \ge \max_{i\in S} h_i$.
\end{proof}

\begin{lemma}\label{lem:jhat-bound}
If $|h_i - g_i| \le \varepsilon_i$ for all $i \in S$, then
\[
\J(S) \le \Jh + \textstyle\sum_{i\in S}\varepsilon_i - \min_{i\in S}\varepsilon_i,
\]
where $\Jh = B_S(g)$.
\end{lemma}

\begin{proof}
Let $j^\star = \arg\max_{i\in S} g_i$. Since $\max_i h_i \ge h_{j^\star}$,
\begin{align*}
B_S(h) - B_S(g) &\le \textstyle\sum_{i\in S}(h_i - g_i) - (h_{j^\star} - g_{j^\star}) \\
&= \textstyle\sum_{i\ne j^\star}(h_i - g_i) \le \sum_{i\ne j^\star}\varepsilon_i,
\end{align*}
which is at most $\sum_i \varepsilon_i - \min_i \varepsilon_i$.
\end{proof}

\subsection{Correlation of Prediction and Selection Proxies with Evaluation Score}
\label{app:components}
Figure~\ref{fig:app-components} plots evaluation score against each proxy over the full trajectory. $\Jh/f$ decreases with score on every task. The points form groups by scheduler: BD and PD at $T{=}512$ commit one token per step ($\Jh{=}0$), EB commits few tokens per step, and the remaining configurations are more parallel, whereas $\Mh/f$ does not: it is uncorrelated or positively correlated with score over the full trajectory ($0.00$ to $+0.39$) and positively correlated at every early prefix. Across configurations, score therefore follows \emph{which positions} are committed together rather than \emph{how confidently} each is predicted; \S\ref{sec:channels} tests this directly.
\subsection{Setup: Synthetic Grammar}
\label{app: synthetic}

\subsubsection{Grammar}
\begin{figure*}[t]
\centering
\includegraphics[width=\textwidth]{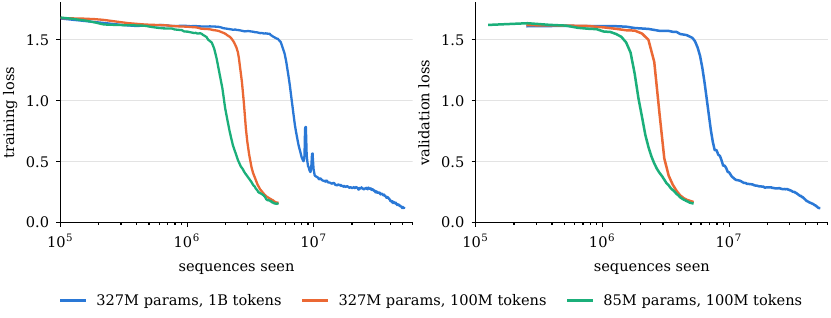}
\caption{Training (left) and validation (right) masked cross-entropy loss on the PCFG against the number of training sequences seen, for the 300M model trained on 1B tokens used in our experiments and two other variants trained on 100M tokens.}
\label{fig:pcfg-training}
\end{figure*}
The grammar is a probabilistic context-free grammar (PCFG) over a small C-like language with start symbol \textit{Prog}. Each rule has a probability, and the probabilities of all rules with the same left-hand side sum to one. The nonterminals cover programs and statements (\textit{Prog}, \textit{Stmt}, \textit{Decl}, \textit{Assign}, \textit{If}, \textit{While}, \textit{For}, \textit{Switch}), conditions (\textit{Cond}), and a standard \textit{Expr}/\textit{Term}/\textit{Factor} hierarchy over $+$, $-$, $*$, $/$, and parentheses. Representative rules are:
\begin{align*}
\mathit{Prog} \to\ & \mathit{Stmt}\ \mathit{Prog}\ (0.70) \mid \mathit{Stmt}\ (0.30),\\[2pt]
\mathit{Stmt} \to\ & \mathit{Decl}\ (0.18) \mid \mathit{Assign}\ (0.22)\\
\mid\ & \mathit{If}\ (0.14) \mid \mathit{While}\ (0.08)\\
\mid\ & \mathit{For}\ (0.08) \mid \mathit{Return}\ (0.10) \mid \ldots
\end{align*}
Identifiers, fields, and numeric literals are collapsed to the terminals \textit{id}, \textit{fld}, \textit{num}, and \textit{flt}, so the grammar models syntax only. There are 48 terminals; adding the special tokens \texttt{<pad>}, \texttt{<mask>}, and \texttt{<eos>} gives a vocabulary of 51 tokens. Sampled strings have 64--127 tokens, and the model context is 128 positions, with one position reserved for \texttt{<eos>}.

\subsubsection{Synthetic Data Generation and Training Experiments}
We sample strings until a 1B token budget is reached and hold out a disjoint 5\% split for validation. We train a LLaDA-style MDLM with $327M$ parameters over a vocabulary of $51$ tokens, using independent masking~\citep[Eq.~3]{nie2026large}, for $400k$ steps with batch size 128, AdamW (weight decay $0.1$), gradient clipping at $1.0$, bfloat16 mixed precision, and a learning rate warmed up over $5000$ steps to $4{\times}10^{-4}$ and decayed to $10^{-5}$. To check that this model is not undertrained, we also train two variants on a 100M-tokens budget with  identical settings except for the number of steps. All three runs show the same dynamics (Figure~\ref{fig:pcfg-training}): validation loss plateaus near $1.6$ before dropping sharply, and the drop comes later with more data (about $20k$ steps for the $327M$ parameters model on $100M$ token budget, $30k$ steps for the $85M$ parameters model on $100M$ token budget, and $50k$ steps for the $300M$ parameters model on 1B tokens). The $327M$ parameters model trained on 1B token budget reaches the lowest validation loss ($\approx0.12$, against $\approx0.15$ for both $100M$ token budget runs), so we use it for all experiments. Validation uses masked cross-entropy on the held-out split every $2000$ steps.

\subsubsection{Exact oracle Error Computation}
For exact inference, we convert the grammar to Chomsky Normal Form  and run the inside-outside algorithm over a Cocke-Younger-Kasami (CKY) chart~\citep{YOUNGER1967189}, a dynamic program that scores every span of the sequence under every nonterminal. Given a partially revealed sequence $X_t$, the engine computes the partition function over all completions consistent with $X_t$ and, from it, the exact marginal $q(x_i \mid X_t)$ at every masked position. The chart is updated incrementally as tokens are committed. From these quantities we compute $\M_t$ as the KL divergence between the oracle and model marginals on the selected set (Eq.~\ref{eq:M}), and $\J_t$ as the total correlation of the oracle joint over the selected set (Eq.~\ref{eq:J}).

\paragraph{Approximation for large sets:} Exact $\J_t$ on a set $S$ is the multi-information
$\J_t(S)=\textstyle\sum_{i\in S}H(X_i)-H(X_S)$, which requires the oracle joint probability over $S$ at a cost of $48^{|S|}$; we compute it exactly for $|S|\le3$. For larger sets we order the positions of $S$ by index and use
the chain rule, truncated to the $k$ nearest earlier members $L_i\subset S$ of each position $i$:
\begin{equation}
\textstyle
\J_t(S)\approx\sum_{i\in S}\big[H(X_i)-H(X_i\mid X_{L_i})\big]
\label{eq:jt-chain}
\end{equation}
where each term equals $\J_t(L_i\cup\{i\})-\J_t(L_i)$ and is computed exactly on at most three positions. We use $k{=}2$ for $|S|\le6$ and $k{=}1$ otherwise, Eq.~\ref{eq:jt-chain} sums the pairwise dependence between consecutive selected positions. Since conditioning on fewer positions cannot decrease entropy, the approximation is a lower bound on $\J_t$ that ignores longer-range dependence within $S$. 

\subsection{PCFG Decoding Configurations}
\label{app:pcfg-configs}
\begin{table}[t]
\centering
\small
\setlength{\tabcolsep}{5pt}
\begin{tabular}{@{}lccc@{}}
\toprule
Scheduler & Budget $T$ & Tokens/step & Steps run \\
\midrule
PD, BD               & 64  & 2                  & 64 \\
Top-$k$-C, Top-$k$-M & 128 & 2 ($k{=}2$)        & 64 \\
EB                   & 128 & adaptive ($\approx$1) & $\approx$125 \\
DUS                  & 32  & $\approx$4         & 32 \\
\bottomrule
\end{tabular}
\caption{Decoding configurations on the PCFG ($L{=}128$, EOS-based early
stopping).}
\label{tab:pcfg-configs}
\end{table}
We decode sequences of length $L{=}128$ with each scheduler, using
EOS-based early stopping throughout. Step budgets are chosen so that each
scheduler runs in its intended regime (Table~\ref{tab:pcfg-configs}): PD
and BD use $T{=}64$ so that two tokens are revealed per step, matching the
fixed $k{=}2$ of Top-$k$-C and Top-$k$-M, which therefore also finish in
64 steps; EB sets the number of tokens per step adaptively within a
128-step budget; and DUS, whose reveal pattern is fixed in advance, uses
$T{=}32$.

\end{document}